\documentclass[11pt]{article}

\usepackage[margin=1in]{geometry}
\usepackage[T1]{fontenc}
\usepackage{newtxtext}
\usepackage{newtxmath}
\usepackage[protrusion=true,expansion=true]{microtype}
\usepackage{amsmath,mathtools}
\usepackage{booktabs,multirow,array}
\usepackage{graphicx}
\usepackage{float}
\usepackage{placeins}
\usepackage{xcolor}
\usepackage{algorithm}
\usepackage[noend]{algpseudocode}
\usepackage{enumitem}
\usepackage[numbers,sort&compress]{natbib}
\usepackage[colorlinks=true,linkcolor=blue!50!black,citecolor=blue!50!black,urlcolor=blue!50!black]{hyperref}
\usepackage[capitalize,noabbrev]{cleveref}
\usepackage{caption}
\setlist{nosep,leftmargin=1.4em}

\newcommand{\dad}{DAD}
\newcommand{\dadr}{DADR}
\newcommand{\M}{\mathcal{M}}
\newcommand{\Dhat}{\hat{D}}
\newcommand{\rng}[2]{\,{\scriptsize\textcolor{black!60}{#1--#2}}}

\DeclareMathOperator{\KL}{KL}

\title{DADR: Dependence-Aware Drafting and Revision\\ for Sampling Text from Masked Diffusion Language Models}

\author{%
  Yixia Yu\thanks{Equal contribution.}\qquad
  Qingyue Zhu\footnotemark[1]\qquad
  Shengjie Wang\thanks{Corresponding author: \texttt{sw5973@nyu.edu}.}\\[6pt]
  NYU Shanghai}
\date{}

\begin{document}
\maketitle

\begin{abstract}
Masked diffusion language models write in parallel: each forward pass predicts every masked position, and the decoder chooses which predictions to commit. Positions committed in the same pass are sampled independently, so this choice controls how much of the model's joint distribution is lost. Most published decoders commit the most confident positions and were developed for greedy reasoning. When tokens are sampled for open-ended text on LLaDA-8B without semi-autoregressive blocks, top-$k$ and threshold confidence decoders fall into repetition loops in 92--96\% of outputs. We propose \dadr{}, a training-free decoder with two stages. A dependence-aware draft (\dad{}) builds each pass's commit set greedily under a pairwise cost model in which dependence falls with distance and grows with the entropy of both positions; the model is fitted once to counterfactual measurements on a small masked diffusion model and reused unchanged. Spaced revision then redraws every 12th token from a single forward pass, approximating a sweep of single-site Gibbs sampling with 12 passes instead of 768. Because MAUVE does not separate the strongest decoders in this setting, our primary measure is a blind pairwise LLM judge, with each comparison and its decision criterion recorded before decoding. On LLaDA-8B-Base continuation with 96 forward passes, the judge prefers \dadr{} to each of seven baselines that avoid the collapse in 83--92\% of pairs (120 pairs per comparison; the preference holds on each of three seeds), at matched wall-clock time. Human text and a same-size autoregressive model are still preferred to \dadr{}, and on greedy math reasoning confidence-based decoders remain far better.
\end{abstract}

\section{Introduction}
\label{sec:intro}

Masked diffusion language models generate text by iterative unmasking \citep{austin2021d3pm,lou2024sedd,sahoo2024mdlm}. Starting from a fully masked continuation, each forward pass returns a distribution for every masked position, and the decoder commits some of them before the next pass. LLaDA-8B \citep{nie2025llada} brought this family to the scale of standard autoregressive models, and backbones such as DiffuMamba \citep{singh2025diffumamba} make each pass cheaper. The appeal is parallelism: a 768-token continuation can be written in 96 passes instead of 768.

Committing positions in parallel has a cost. Positions committed in the same pass are drawn from their marginals, independently of each other, although the model's joint distribution couples them: two adjacent masked positions may each have a plausible token while the pair is incompatible. Under a fixed budget of passes, the choice of positions therefore determines how much of this coupling is ignored, and with it the quality of the text.

Most decoders choose by confidence. Top-$k$ confidence \citep{ghazvininejad2019maskpredict,chang2022maskgit}, the confidence thresholds of Fast-dLLM \citep{wu2025fastdllm}, the entropy-bounded EB-Sampler \citep{benhamu2025eb} and KL-adaptive stability sampling \citep[KLASS;][]{kim2025klass} commit the positions the model is most certain about. A second family spaces positions apart without looking at the model's outputs, such as dilated unmasking \citep[DUS;][]{luxembourg2026dus} and bisection orders \citep{bansal2026walkfast}. Recent rules estimate the dependence between candidates directly, through conditional-independence tests \citep{azangulov2025punt}, attention \citep{sahin2026adas}, probes inside the forward pass \citep{oved2026coupling}, or a kernel estimated from the weights \citep{tsui2026lattice}. Remasking samplers revise committed tokens \citep{wang2025remdm,shah2026care}. The confidence-based and dependence-aware rules were mostly developed and evaluated with greedy decoding on math and code. Open-ended text is a different regime, because there tokens must be sampled. On LLaDA-8B-Base continuation with sampled tokens and without semi-autoregressive blocks, top-$k$ and threshold confidence decoders fall into repetition loops in 92--96\% of outputs, and EB-Sampler in 11--12\% (\cref{sec:collapse}). We call the decoders that avoid this collapse \emph{sampling-compatible}.

\begin{figure}[t]
  \centering
  \includegraphics[width=\linewidth]{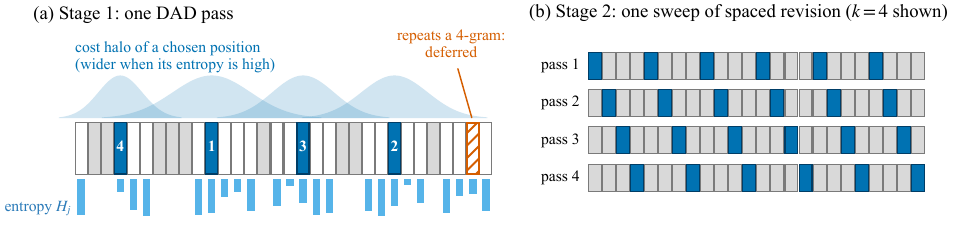}
  \caption{\dadr{}. (a) One pass of the dependence-aware draft on a toy strip: grey cells are committed, white cells masked, with their entropy below. The pass starts at a random masked position (1) and repeatedly adds the position with the least summed cost to those already chosen (2, 3, 4); the cost of a chosen position spreads further when its entropy is high. A position whose proposed token would repeat a 4-gram is deferred. (b) One sweep of spaced revision: each pass masks every $k$-th token (blue) of the finished draft and redraws all of them from one forward pass, subject to a 4-gram guard. \dadr{}-96 uses 48 draft passes and 4 sweeps with $k = 12$.}
  \label{fig:method}
\end{figure}

We propose \dadr{}, a training-free decoder for this regime (\cref{fig:method}). Its first stage, the \emph{dependence-aware draft} (\dad{}), builds each pass's commit set greedily, adding the masked position with the smallest predicted dependence on those already chosen. The prediction comes from a three-feature cost model, fitted once to counterfactual measurements on a frozen 290M-parameter DiffuMamba and reused unchanged on LLaDA-8B: dependence falls by more than two orders of magnitude from neighboring positions to positions more than 64 tokens apart, and at any distance it grows with the entropy of both positions. \dad{} also defers tokens that would repeat a 4-gram and commits few positions in early passes. The second stage, \emph{spaced revision}, masks every 12th token of the draft and redraws them all from one forward pass. Positions 12 apart interact weakly (\cref{sec:why-revision}), so this is close to redrawing each token alone given both sides: four sweeps of 12 passes approximate four sweeps of single-site Gibbs sampling \citep{geman1984gibbs}. The full decoder, \dadr{}, uses the same 96 passes as the baselines, and no network is trained.

Evaluation is a second obstacle, because automatic metrics do not resolve the comparison. In this setting MAUVE \citep{pillutla2021mauve} scores the three strongest diffusion decoders within seed noise and ranks a 7B autoregressive model, Qwen2.5-7B \citep{qwen2025qwen25}, below all of them, and matching human unigram entropy requires temperatures at which Gen PPL (perplexity under GPT-2 Large) is 5--10 times its value on human text (\cref{sec:metrics}). We therefore use a blind pairwise judge (Claude Opus 5.5) that compares two continuations of the same prompt, trimmed to equal length, in random order and without decoder names, and we recorded every comparison and its decision criterion before decoding.

\paragraph{Contributions.}
\begin{itemize}
  \item A counterfactual measurement of the dependence between positions committed in the same pass of a frozen masked diffusion model, and a cost model in distance and the two entropies that explains 63\% of its variance on held-out states (\cref{sec:dependence}).
  \item \dadr{}, a training-free decoder that combines dependence-aware greedy drafting with spaced revision, a cheap approximation of Gibbs sampling (\cref{sec:method}).
  \item Evidence that, for sampled open-ended text, top-$k$ and threshold confidence decoders collapse and automatic metrics do not rank the remaining decoders, with a blind-judge protocol whose decision criteria were recorded in advance (\cref{sec:setup,sec:collapse,sec:metrics}).
  \item On LLaDA-8B-Base with 96 passes, the judge prefers \dadr{} to each of seven sampling-compatible baselines (83--92\% of pairs pooled over seeds, at least 77.5\% on each seed), to its own 96-pass draft (64\%, pooled) and to a development-time variant with the same cost model (81\%), at matched wall-clock time (\cref{sec:judge,sec:speed}).
\end{itemize}

\section{Background}
\label{sec:background}

Let $c$ be a prompt and $x \in (\mathcal{V} \cup \{\texttt{[M]}\})^L$ the continuation, initially all masked. A forward pass on $(c, x)$ returns, for every masked position $i \in \M$, a distribution $p_i(\cdot \mid c, x)$ over the vocabulary. A decoder with a budget of $K$ passes chooses at pass $t = 1, \dots, K$ a set $S_t \subseteq \M$, draws $x_i \sim p_i$ independently for $i \in S_t$ (here with temperature and top-$p$ truncation \citep{holtzman2020degeneration}), and removes $S_t$ from $\M$; the last pass commits all remaining positions.

Drawing the positions of $S$ independently replaces the model's joint distribution over $x_S$ by the product of its marginals. The divergence between the two is the total correlation of $x_S$ given the current state, and for two positions it is their mutual information. It cannot be computed during decoding, but it can be estimated. For a pair we use the expected shift that committing $i$ causes at $j$,
\begin{equation}
  D(i \to j) = \mathbb{E}_{x_i \sim p_i}\, \KL\!\big(p_j(\cdot \mid c, x, x_i) \,\big\|\, p_j(\cdot \mid c, x)\big),
  \label{eq:D}
\end{equation}
which equals the conditional mutual information $I(X_i; X_j \mid c, x)$ when the model's conditionals are consistent with one joint distribution. A decoder should avoid committing pairs with large $D$ in the same pass.

\section{Measuring within-pass dependence}
\label{sec:dependence}

We estimated $D(i \to j)$ (\cref{eq:D}) on a frozen 290M-parameter DiffuMamba \citep{singh2025diffumamba} that we trained on DCLM \citep{li2024dclm} (\cref{sec:setup}). We took 400 intermediate states from random-order decoding runs. In each state we chose 24 masked source positions; for each source we drew 4 tokens from its tempered distribution ($T=0.9$), committed each in a separate forward pass, and recorded the KL at every other masked position, giving 1.2 million pairs.

\begin{figure}[t]
  \centering
  \includegraphics[width=\linewidth]{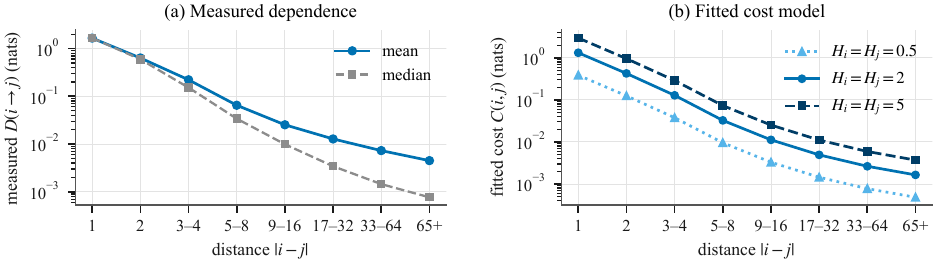}
  \caption{Within-pass dependence on DiffuMamba-290M. (a) Measured $D(i \to j)$ (\cref{eq:D}) against distance, over 1.2 million pairs; it falls by a factor of about 370 from neighbors to positions more than 64 apart. (b) The fitted cost $C(i,j)$ (\cref{eq:model,eq:cost}) for three entropy levels: at a given cost, uncertain pairs must be further apart.}
  \label{fig:dependence}
\end{figure}

\Cref{fig:dependence}a shows that the mean dependence is 1.65 nats between neighbors, 0.22 at distance 3--4, 0.025 at 9--16 and 0.0045 beyond 64. At a given distance, pairs in which both positions are uncertain depend on each other more: within each distance bin up to 64, the Spearman correlation of $D$ with $H_i H_j$ is 0.49--0.73. We fit, by least squares on 300 of the states,
\begin{equation}
  \log \Dhat(i \to j) = w_0 + w_{\mathrm{bin}(|i-j|)} + a \log(H_i + \epsilon) + b \log(H_j + \epsilon),
  \label{eq:model}
\end{equation}
with eight distance bins $\mathrm{bin}(\cdot)$, entropies $H$ of the tempered distributions and $\epsilon = 10^{-4}$. On the 100 held-out states the model explains 63\% of the variance of $\log D$; distance alone explains 38\% and the two entropies alone 23\%. The fitted exponents are $a = 0.34$ and $b = 0.55$, and the distance weights fall from $+3.27$ at distance 1 to $-3.42$ beyond 64. Adding the number of committed tokens between $i$ and $j$ raises the explained variance to 70\%; we did not use this feature. The decoder uses the symmetric cost
\begin{equation}
  C(i, j) = \Dhat(i \to j) + \Dhat(j \to i),
  \label{eq:cost}
\end{equation}
under which two uncertain positions need more room between them than two confident ones (\cref{fig:dependence}b). We did not refit the model for LLaDA-8B: all LLaDA results use these DiffuMamba coefficients. Because \dad{} uses no threshold (\cref{sec:dad}), multiplying every cost by a constant leaves its choices unchanged, so only the shape of the cost carries over. An indirect fit on LLaDA-8B-Base has the same qualitative shape, with distance weights that fall steeply up to distance 16 (\cref{app:llada-fit}).

\section{Method}
\label{sec:method}

\subsection{Stage 1: the dependence-aware draft (\dad{})}
\label{sec:dad}

\Cref{alg:dad} gives one pass of \dad{}. Three choices define it.

\paragraph{Greedy set construction.} Each pass starts from one masked position drawn uniformly at random, which keeps the order stochastic and the outputs diverse. \dad{} then repeatedly adds the masked position whose summed cost to the positions already chosen, $\sum_{i \in S} C(i, j)$, is smallest, until the pass's quota is reached. The cost depends only on the distance and the two entropies, so updating all incremental costs after each addition is one vector operation over the masked positions. There is no threshold; the schedule sets the number of commits per pass.

\paragraph{Few commits in early passes.} After pass $t$ of $K$, a fraction $(t/K)^\rho$ of the continuation is committed, with $\rho = 1.5$. With $K = 48$ and $L = 768$ the quota grows from 3 positions in the first pass to 23--24 in the last passes. \citet{baule2026rsa} finds that dependence errors concentrate in the early passes, when little context has been written.

\paragraph{Repetition deferral.} Before selection, every masked position $j$ has a proposed token $\tilde{x}_j \sim p_j$. If $\tilde{x}_j$ would complete a 4-gram that already occurs in the committed continuation, with the other three tokens of the window committed, $j$ is moved behind all other positions for this pass. The token is neither changed nor banned: $j$ stays masked and is proposed again from the next pass's context. Without this rule, greedy selection doubles within-sample repetition on DiffuMamba (the share of repeated 4-grams, rep-4, is 0.058 compared with 0.027 for distance-only spacing), because positions that copy an earlier phrase have low entropy, hence low cost, and each committed copy makes the next one cheaper.

\begin{algorithm}[t]
\caption{One pass of the dependence-aware draft (\dad{})}
\label{alg:dad}
\begin{algorithmic}[1]
\Require state $(c, x)$ of length $L$, masked set $\M$, pass $t \in \{1, \dots, K\}$, cost $C$ (\cref{eq:cost}), exponent $\rho$
\State run the model on $(c, x)$; for $j \in \M$ get $p_j$, its entropy $H_j$, and a proposal $\tilde{x}_j \sim p_j$
\State $n_t \gets |\M| - \lfloor L\,(1 - (t/K)^\rho) \rfloor$ \Comment{quota; $n_K = |\M|$}
\State $\mathcal{R} \gets \{ j \in \M : \tilde{x}_j \text{ completes a 4-gram already in } x\}$ \Comment{deferred positions}
\State $S \gets \{ j_0 \}$ with $j_0$ uniform on $\M \setminus \mathcal{R}$ (on $\M$ if $\M \setminus \mathcal{R} = \emptyset$)
\While{$|S| < n_t$}
  \State $j^\star \gets$ the $j \in \M \setminus S$ minimizing $\big(\mathbf{1}[j \in \mathcal{R}],\ \sum_{i \in S} C(i, j)\big)$ in lexicographic order
  \State $S \gets S \cup \{ j^\star \}$
\EndWhile
\State $x_j \gets \tilde{x}_j$ for $j \in S$; \quad $\M \gets \M \setminus S$
\end{algorithmic}
\end{algorithm}

\subsection{Stage 2: spaced revision}
\label{sec:revision}

A finished draft still contains tokens that were committed with little context, and the last draft pass, which must commit every remaining position, is the most dependent: on DiffuMamba it carries 41--58\% of a draft's summed dependence, whereas outside it \dad{}'s sets carry only 7--11\% of the dependence of random sets of the same size (\cref{app:pairwise}). Single-site Gibbs sampling would address this: mask one token, redraw it given everything else, and repeat for every position. Each redraw costs a forward pass, so one sweep costs 768 passes.

Spaced revision redraws many tokens per pass (\cref{fig:method}b). With spacing $k$, pass $r = 1, \dots, k$ of a sweep masks the continuation positions $P_r = \{i : i \equiv r \pmod k\}$; for $k = 12$ these are 64 positions, 12 apart. One forward pass gives each $i \in P_r$ a distribution $p_i(\cdot \mid c, x_{\setminus P_r})$ conditioned on all unmasked text, and all 64 tokens are redrawn from it. Because the masked positions are far apart, each conditional is close to the leave-one-out conditional of exact Gibbs sampling (\cref{sec:why-revision}). One sweep of $k$ passes redraws every token exactly once; the prompt is never changed. A repetition guard then checks the changed positions from left to right: for position $i$ it counts the 4-gram windows containing $i$ whose 4-gram occurs at least twice in the continuation, and rejects the redraw, keeping the old token, if the count increases. On LLaDA-8B the guard rejected 6.8\% of the redraws that changed a token.

\subsection{Budgets and cost}
\label{sec:budgets}

\dadr{}-96 uses 48 draft passes and 4 sweeps with $k = 12$, 96 passes in total; we write \dadr{} for \dadr{}-96 and \dad{}-$K$ for a draft of $K$ passes. \dadr{}-48 uses 24 draft passes and 3 sweeps with $k = 8$ (96 positions per pass) and redraws at temperature 0.98. On LLaDA, both stages of \dadr{}-96 sample with the baselines' temperature and top-$p$. All settings ($\rho$, the split between draft and revision, $k$, the number of sweeps, the redraw temperature of \dadr{}-48 and the 4-gram rules) were chosen on DiffuMamba development prompts and confirmed on held-out prompt sets there (\cref{app:mamba}); on LLaDA we only decided, in two pilot rounds, to truncate the redraws with top-$p$ (\cref{app:pilot}). Beyond the forward passes, \dad{} computes one entropy per masked position and a greedy selection whose cost is linear in the number of masked positions per added commit, and revision adds only the $n$-gram checks.

\section{Experimental setup}
\label{sec:setup}

\paragraph{Models.} Our main model is LLaDA-8B-Base \citep{nie2025llada}, frozen. Our second model is a 290M-parameter DiffuMamba (12 layers of width 960, bidirectional Mamba-2 \citep{dao2024mamba2} mixers, MDLM objective, GPT-2 tokenizer \citep{radford2019gpt2}) that we trained on 25B DCLM tokens following \citet{singh2025diffumamba}. LLaDA-8B-Instruct is used only for the GSM8K check in \cref{sec:limitations}.

\paragraph{Task.} Each prompt is the first 256 GPT-2 tokens of a DCLM web document from shards held out from our DiffuMamba training, re-encoded with the LLaDA tokenizer; the decoder writes 768 tokens without semi-autoregressive blocks. The main comparison uses 500 development prompts (the pilot rounds of \cref{app:pilot} used 50 of them) and three sampling seeds per decoder. All decoders sample with temperature 0.9, top-$p$ 0.9 and top-$k$ 4096, and use 96 passes unless stated.

\paragraph{Baselines.} We implemented every baseline in the same sampler. \emph{Random~8} commits 8 positions chosen uniformly at random per pass, a fixed-rate version of the random-order ancestral sampler of MDLM \citep{sahoo2024mdlm}. \emph{DUS post-filter} applies the post-filter of \citet{luxembourg2026dus} to a random order: a candidate is accepted only if it is at least $\max(1, \lfloor |\M| g_0 / L \rfloor)$ positions from those already accepted in the pass, with $g_0 = 96$; to keep 8 commits per pass we lower the gap when fewer than 8 qualify. \emph{Bisection order} \citep{bansal2026walkfast} commits 8 positions per pass in bit-reversed order. \emph{KLASS (random floor)} \citep{kim2025klass} adds positions with confidence above 0.9 and a KL below 0.01 to the previous step on top of 8 random positions per pass; extra commits end decoding early, but at temperature 0.9 the test rarely fired (95.998 passes on average), so this baseline is close to Random~8. \emph{ReMDM-loop} \citep{wang2025remdm} uses the paper's inference-time-scaling schedule for OpenWebText ($t_\text{on} = 0.55$, $t_\text{off} = 0.05$, $\alpha_\text{on} = 0.9$, $\eta = 0.02$): of its 96 passes, 44 unmask until 90\% of the continuation is written, 48 remask and redraw at that level, and the last 4 unmask the rest. \emph{ReMDM-confidence} and \emph{CaRE-entropy} use the same loop but remask the committed tokens with the lowest confidence at commit time or with the highest entropy, two remasking choices evaluated in CaRE \citep{shah2026care}. The \emph{dependence budget} is a development-time variant of our method: it uses the same cost model but accepts random-order candidates while the summed predicted dependence of the pass stays below $\delta$, with $\delta = 0.062$ calibrated to 96 passes (93.7 on average). Confidence-based decoders (top-8 confidence, Fast-dLLM thresholds $\tau = 0.7$ and $0.9$ \citep{wu2025fastdllm}, EB-Sampler with entropy bounds $\gamma = 1$ and $4$ \citep{benhamu2025eb}) are screened in \cref{sec:collapse}; the decoders that survive screening are the sampling-compatible ones. As references, not baselines, we include the human continuation and Qwen2.5-7B (base) \citep{qwen2025qwen25} writing the same 768 tokens autoregressively with the same sampling settings.

\paragraph{Automatic metrics.} Each continuation is cut at the first end-of-text token and re-tokenized with GPT-2. We report Gen PPL (perplexity of the continuation under GPT-2 Large, without the prompt), MAUVE \citep{pillutla2021mauve} with respect to the human continuations of the same prompts (GPT-2 Large features of the last token, $n/10$ k-means clusters, mean over 5 clustering seeds), Self-BLEU-4 across the 500 samples of a seed \citep{zhu2018texygen}, rep-4 (one minus the fraction of distinct 4-grams within a sample), and the number of outputs caught in a repetition loop (rep-4 above 0.5).

\paragraph{Blind pairwise judge.} For each comparison and seed we draw 40 prompts. The two continuations of a prompt are cut at the first end-of-text token, trimmed to the length of the shorter one and to at most 1,500 characters (at a word boundary; about the first half of a continuation), shown after the last 1,200 characters of the prompt, placed in random order and given random identifiers. Items from all comparisons of a round are shuffled together into packets of 20--25 pairs. Each packet is judged by a fresh instance of Claude Opus 5.5 (\texttt{claude-opus-5-5}, run as an agent with default sampling settings), which is instructed to read only its packet; the answer key is moved out of its directory during judging. The judge picks the continuation that reads more like natural, coherent text written by a person and fits the beginning better, considering fluency, invented or garbled words, topic, internal consistency and repetition and ignoring length; it must pick one, and gives a confidence and a short reason (\cref{app:judge}). Over all 1,440 pairs judged in these rounds, including comparisons between baselines not reported here, the judge chose the first position in 48.5\% of cases.

\paragraph{Decision rules.} The judge became the primary measure after two pilot rounds in which it and MAUVE disagreed (\cref{app:pilot}), before any sample of the main comparison was decoded. Each comparison of \dadr{} with a baseline in \cref{tab:main} and its criterion, a 95\% interval for the win rate that lies above 50\%, were then recorded in a timestamped commit of our repository before the samples of \dadr{} and of the newly added baselines were decoded. The Random~8 and DUS post-filter samples were reused from an earlier comparison that used identical settings and was decoded before any judging. The Qwen2.5-7B reference was recorded against an earlier variant of \dadr{} (temperature 0.95) and judged against \dadr{} at 0.9, and the comparison with human text was added during judging. The log is released with the code; it gives each rule as committed, its commit time and the time GitHub received the commit, and the queue times of the samples. We apply the criterion to the 120 pairs pooled over three seeds, with a Wilson interval \citep{wilson1927}, and also report each seed. Automatic-metric clauses specified before the judge became primary are kept and reported: against the DUS post-filter and ReMDM-loop, a MAUVE difference larger than the seed spread of either decoder with at least two of three seeds agreeing, rep-4 at most 0.01 higher and Self-BLEU-4 at most 0.005 higher. When the last four baselines were added, the clauses were extended to the strongest of them. Where these clauses and the judge disagree, we say so.

\section{Results}
\label{sec:results}

\subsection{Confidence-based decoders collapse when tokens are sampled}
\label{sec:collapse}

\begin{figure}[t]
  \centering
  \includegraphics[width=\linewidth]{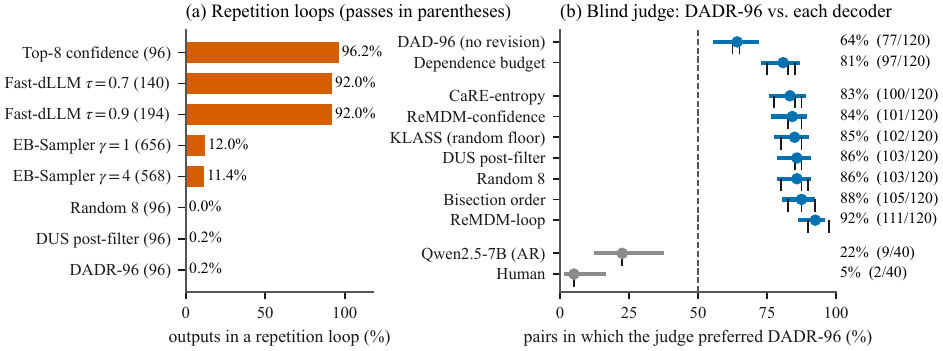}
  \caption{Main results on LLaDA-8B-Base continuation. (a) Share of 500 outputs in a repetition loop (rep-4 $> 0.5$); confidence-based decoders (vermilion) collapse even with more passes. (b) Share of blind pairs in which the judge preferred \dadr{}-96, pooled over 3 seeds (dot, Wilson 95\% interval; 120 pairs); ticks mark the three seeds (40 pairs each). Grey rows are references judged on one seed. \dadr{}-96 is preferred to every sampling-compatible baseline on every seed, and human text and Qwen2.5-7B are preferred to \dadr{}-96.}
  \label{fig:results}
\end{figure}

\begin{figure}[t]
  \centering
  \includegraphics[width=\linewidth]{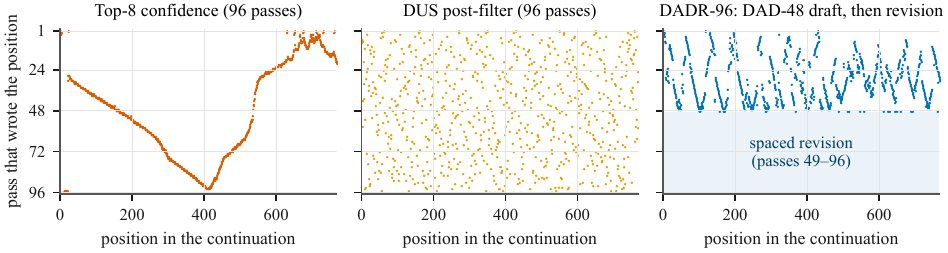}
  \caption{Which pass wrote each position, on one LLaDA-8B-Base prompt (real traces; each dot is one of the 768 positions). Top-8 confidence writes the right end first, then two fronts that meet and loop. DUS scatters single tokens. The \dad{}-48 draft of \dadr{}-96 plants anchors and grows them, mostly to the right; the remaining 48 passes (shaded) are revision. The \dadr{} trace comes from a run at temperature 0.95, the others at 0.9.}
  \label{fig:trace}
\end{figure}

\Cref{fig:results}a shows the share of LLaDA-8B-Base continuations that end in a repetition loop. Top-8 confidence loops in 96\% of outputs and the Fast-dLLM thresholds in 92\%, although the thresholds use 140 and 194 passes. EB-Sampler loops in 11--12\% with 568--656 passes. Every other decoder loops in at most 0.6\% of outputs on any seed (3 of 500; pooled counts in \cref{tab:main}). The looping outputs have Gen PPL of 1.7--2.1, far below the human value of 22.7, so Gen PPL alone rewards collapse. \Cref{fig:trace} shows the mechanism on one prompt: top-8 confidence writes the right end first, then advances one front from each side, and both lock into repeated phrases; whitespace and line breaks make up 49\% of the tokens it writes in early passes, compared with 8--10\% for random order, the DUS post-filter and \dad{} (\cref{app:order}). We exclude these five decoders from the comparisons below. All decoders here run without semi-autoregressive blocks, as the task requires a single 768-token continuation; blocks reduce but do not remove the collapse (\cref{sec:limitations}).

\subsection{Automatic metrics do not separate the remaining decoders}
\label{sec:metrics}

\Cref{tab:main} lists the automatic metrics of the remaining decoders. MAUVE spans 0.735--0.828, and the three highest overlap seed by seed: \dadr{} 0.812--0.853, \dad{}-96 0.821--0.840, DUS post-filter 0.807--0.835. By the pre-specified MAUVE clause, \dadr{} beats ReMDM-loop but not the DUS post-filter. Of the four baselines added last, it beats CaRE-entropy, against which the judge's preference was weakest ($+0.088$, three of three seeds), but not KLASS, which has the highest MAUVE of the four ($+0.048$, below KLASS's seed spread of 0.073). MAUVE also ranks Qwen2.5-7B below every diffusion decoder (0.675), although Qwen's only weakness visible in the table is repetition (rep-4 0.103, 14 loops in 500). Gen PPL separates the decoders, but \dadr{} and \dad{}-96 fall below the human value (14.0 and 15.1, compared with 22.7), so lower is not simply better.

A common remedy is to compare decoders at equal diversity, raising each decoder's temperature until its unigram entropy matches that of human text (5.28 nats). On 128 separate calibration prompts this requires temperatures of 1.21--1.39 for random order, the DUS post-filter, \dad{}, ReMDM-loop and \dadr{}, where Gen PPL is 121--223, 5--10 times the human value (\cref{app:calibration}). At these temperatures every decoder writes largely incoherent text, and a comparison of readability there says little about decoding at usable temperatures. We therefore compare all decoders at temperature 0.9, report diversity separately, and decide with the judge.

\begin{table}[t]
\centering
\caption{Continuation on LLaDA-8B-Base (256-token prompts, 768-token continuations, temperature 0.9, top-$p$ 0.9). All decoders use 96 passes, except the dependence budget (93.7 on average). Automatic metrics are means over 3 seeds $\times$ 500 prompts (one seed for the references); small numbers give the range of MAUVE over seeds. Loops: outputs with rep-4 $> 0.5$, of 1,500 (500 for the references). Judge: share of blind pairs in which the judge preferred \dadr{}-96 (Wilson 95\% interval; 120 pairs pooled over 3 seeds, 40 for the references), judged on the first $\le$1,500 characters of each continuation. MAUVE does not separate the top decoders; the judge prefers \dadr{}-96 to all of them.}
\label{tab:main}
\small
\setlength{\tabcolsep}{4.5pt}
\begin{tabular}{@{}llrrrrrr@{}}
\toprule
& Decoder & \multicolumn{1}{c}{MAUVE $\uparrow$} & \multicolumn{1}{c}{Gen PPL} & \multicolumn{1}{c}{Self-BLEU-4 $\downarrow$} & \multicolumn{1}{c}{rep-4 $\downarrow$} & \multicolumn{1}{c}{Loops} & \multicolumn{1}{c}{Judge} \\
\midrule
\multirow{2}{*}{Ours} & \textbf{\dadr{}-96} & 0.827\rng{.812}{.853} & 14.0 & 0.329 & 0.039 & 4 & --- \\
 & \dad{}-96 (no revision) & 0.828\rng{.821}{.840} & 15.1 & 0.326 & 0.047 & 3 & 64\% [55, 72] \\
Variant & Dependence budget & 0.803\rng{.756}{.836} & 22.0 & 0.314 & 0.040 & 1 & 81\% [73, 87] \\
\midrule
\multirow{2}{*}{Spacing} & DUS post-filter & 0.821\rng{.807}{.835} & 22.4 & 0.315 & 0.040 & 3 & 86\% [78, 91] \\
 & Bisection order & 0.799\rng{.788}{.816} & 24.5 & 0.310 & 0.038 & 3 & 88\% [80, 92] \\
\multirow{2}{*}{Random} & Random 8 & 0.768\rng{.749}{.796} & 25.6 & 0.309 & 0.036 & 0 & 86\% [78, 91] \\
 & KLASS (random floor) & 0.779\rng{.744}{.817} & 25.7 & 0.308 & 0.037 & 1 & 85\% [78, 90] \\
\multirow{3}{*}{Remasking} & ReMDM-loop & 0.749\rng{.716}{.774} & 28.2 & 0.309 & 0.034 & 0 & 92\% [86, 96] \\
 & ReMDM-confidence & 0.735\rng{.694}{.762} & 19.1 & 0.340 & 0.044 & 4 & 84\% [77, 90] \\
 & CaRE-entropy & 0.739\rng{.718}{.764} & 23.3 & 0.322 & 0.038 & 3 & 83\% [76, 89] \\
\midrule
\multirow{2}{*}{Reference} & \emph{Qwen2.5-7B (AR)} & 0.675 & 8.0 & 0.330 & 0.103 & 14 & 22\% [12, 38] \\
 & \emph{Human} & --- & 22.7 & 0.261 & 0.030 & 0 & 5\% [1, 17] \\
\bottomrule
\end{tabular}
\end{table}

\subsection{The blind judge prefers \dadr{} to every baseline}
\label{sec:judge}

\Cref{fig:results}b and the last column of \cref{tab:main} give the judge's verdicts. \dadr{} is preferred to each of the seven baselines in 83--92\% of pairs. On each seed separately its win rate is at least 77.5\% (31 of 40) and every per-seed bootstrap interval lies above 50\% (\cref{app:extra}). The baselines with the highest MAUVE, the DUS post-filter and bisection order, lose 86\% and 88\% of their pairs; ReMDM-loop, the standard remasking sampler, loses 92\%. The judge's one-sentence reasons often cite invented facts, self-contradiction and drift from the prompt's topic, in the baselines' texts when \dadr{} wins and in \dadr{}'s own text when it loses (examples in \cref{app:cases}).

\paragraph{Ablations.} Compared with its own draft at the same 96 passes, \dadr{} wins 64\% [55, 72] of pairs (62.5--65\% per seed; no single seed is significant): spending half of the budget on revision is better than spending it on a slower draft, although MAUVE does not register the difference (0.827 vs.\ 0.828). Compared with the dependence budget, which uses the same cost model but accepts random-order candidates up to a threshold, \dadr{} wins 81\% [73, 87], and \dad{}-96 alone wins 72.5\% [64, 80] (87 of 120). Greedy construction, the schedule and deferral therefore contribute beyond the cost model itself; we did not ablate them individually on LLaDA. We also did not judge \dad{}-96 against the DUS post-filter at temperature 0.9. On MAUVE the two are tied, and a pilot at mixed temperatures preferred \dad{} in 74\% of 50 pairs (\cref{app:pilot}), so whether the dependence-aware draft beats plain spacing on LLaDA remains open; what the judge establishes is that \dadr{} beats both and that revision improves the \dad{} draft.

\paragraph{Diversity.} \dadr{}'s text is less diverse across samples than that of most baselines: its Self-BLEU-4 (0.329) is 0.007--0.021 higher than every baseline's except ReMDM-confidence (0.340). Against every baseline named in the pre-specified clause, it exceeds the $+0.005$ allowance: the DUS post-filter ($+0.014$), ReMDM-loop ($+0.020$), KLASS ($+0.021$) and CaRE-entropy ($+0.007$). We therefore do not claim equal diversity. Within-sample repetition is within the $+0.01$ allowance against every baseline (rep-4 0.039, compared with 0.034--0.044).

\paragraph{Low perplexity.} \dadr{} has the lowest Gen PPL of all diffusion decoders, below that of human text, and LLM judges may prefer low-perplexity text \citep{wataoka2024selfpref}. Across the seven baselines, the judge's preference for \dadr{} rises with the baseline's Gen PPL (Spearman 0.56 over seven points). Two observations argue against a pure perplexity effect: human text (Gen PPL 22.7) is preferred to \dadr{} in 95\% of pairs, and ReMDM-confidence, the baseline with the lowest Gen PPL (19.1), loses 84\% of its pairs. A baseline whose temperature is lowered until its Gen PPL matches \dadr{}'s would settle the question; we have not run this control.

\paragraph{References.} Human text is preferred to \dadr{} in 95\% of pairs and Qwen2.5-7B in 78\%. The judge's reasons for preferring Qwen are the same as above (\dadr{} drifts, invents facts and contradicts itself), and most pairs that \dadr{} wins against Qwen are ones where Qwen loops. Qwen2.5 was pretrained on about 18T tokens and LLaDA on about 2.3T, so this comparison mixes base-model quality with the cost of parallel decoding. Our claim is limited to diffusion decoders at equal compute.

\subsection{Spaced masking approximates leave-one-out conditionals}
\label{sec:why-revision}

\begin{figure}[t]
  \centering
  \includegraphics[width=\linewidth]{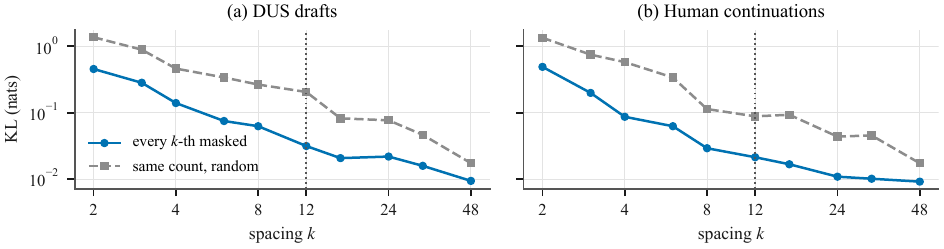}
  \caption{KL between the leave-one-out conditional and the conditional when every $k$-th position is masked, on LLaDA-8B-Base (dotted line: $k=12$, used by \dadr{}-96). At $k=12$ the KL is 6.5 (drafts) and 4.1 (human text) times lower than when the same number of positions is masked at random (grey).}
  \label{fig:probe}
\end{figure}

Spaced revision assumes that masking every $k$-th token gives each masked token nearly the same conditional as masking it alone. We tested this on LLaDA-8B-Base with 48 DUS drafts and 48 human continuations (\cref{fig:probe}). We measure $\KL\big(p_i(\cdot \mid c, x_{\setminus i}) \,\|\, p_i(\cdot \mid c, x_{\setminus P})\big)$ between the leave-one-out conditional and the conditional when the block $P \ni i$ is masked, with untempered distributions. At spacing 12 it is 0.032 nats on drafts and 0.021 on human text. Masking the same number of positions at random gives 0.21 and 0.09, and spacing 2 gives 0.46 and 0.49. Over the four sweeps of \dadr{}-96, about one redraw in five proposes a different token (21.7\% on 100 prompts), and the number of changes falls from sweep to sweep (\cref{fig:trace-counts}). Revision samples rather than searches for corrections: it can replace a reversed statement by one that fits the prompt, and it can also replace a correct word by a neutral or worse one (\cref{app:cases}). LOOT \citep{zalouk2026loot} trains a model to produce leave-one-out predictions; spacing yields close approximations from the frozen model.

\subsection{Wall-clock time}
\label{sec:speed}

We timed all decoders in one job per model, each on one GPU, over 100 prompts (\cref{app:speed}). On LLaDA-8B (H200) a forward pass of a 16-prompt batch takes about 1.2\,s, and selection, entropy and $n$-gram checks add 0--2.2\%: every 96-pass decoder runs within 2.2\% of Random~8 (\dadr{}-96: $+0.7\%$), so the comparisons above are at matched wall-clock time, and \dadr{}-48 runs 1.98$\times$ faster than Random~8. On the 290M DiffuMamba (L40S) the selection overhead is measurable because the forward pass is cheap ($+23.9\%$ for \dad{}-96, $+6.5\%$ for \dadr{}-96, whose revision passes need no selection).

\subsection{A second backbone}
\label{sec:mamba}

We developed \dadr{} on DiffuMamba and confirmed each component on held-out prompt sets drawn only after the corresponding decision rule had been written, using paired Gen PPL and MAUVE rather than the judge (\cref{app:mamba}). On the last two such sets (3,000 prompts each), \dadr{}-96 has 35\% lower Gen PPL than Random~8 (paired ratio 0.653 [0.644, 0.662] on both sets) and 29\% lower than the DUS post-filter (0.710 [0.700, 0.720]), with higher MAUVE and lower rep-4, and \dadr{}-48 beats Random~8 at 96 passes (0.782 [0.772, 0.792], MAUVE $+0.105$). Unlike on LLaDA, \dadr{}'s Gen PPL on DiffuMamba stays above that of human text (28.9 vs.\ 21.9).

\section{Related work}
\label{sec:related}

\paragraph{Masked diffusion language models.} Discrete diffusion with an absorbing mask state \citep{austin2021d3pm,lou2024sedd} was simplified into MDLM \citep{sahoo2024mdlm} and scaled to 8B parameters in LLaDA \citep{nie2025llada}. DiffuMamba \citep{singh2025diffumamba} replaces the Transformer with bidirectional Mamba-2 \citep{dao2024mamba2}, so that no state can be cached across passes and fewer passes is the main lever for speed. Block diffusion generates blocks left to right and trains for it \citep{arriola2025bd3lm,chaturvedi2026bdlm}.

\paragraph{Choosing positions.} Confidence-based unmasking goes back to Mask-Predict \citep{ghazvininejad2019maskpredict} and MaskGIT \citep{chang2022maskgit}. Fast-dLLM \citep{wu2025fastdllm} commits positions above a confidence threshold, EB-Sampler \citep{benhamu2025eb} bounds the summed entropy of a pass, and KLASS \citep{kim2025klass} adds a KL stability test; ParallelBench \citep{kang2026parallelbench} shows that such rules struggle to adapt their degree of parallelism. DUS \citep{luxembourg2026dus} partitions positions into dilated groups to bound the joint entropy gain and proposes the post-filter we use as a baseline. Bisection samplers \citep{bansal2026walkfast} reveal far-apart positions together and prove that lowest-entropy parallel unmasking is not uniformly better than random. PUNT \citep{azangulov2025punt} tests conditional independence between candidates, ADAS \citep{sahin2026adas} discounts confidence by attention to already selected positions, and Measured Coupling \citep{oved2026coupling} probes inside the main forward pass how much unmasking a candidate changes other positions and uses this coupling in a mean-field commit rule on LLaDA. The Lattice of Transition Laws \citep{tsui2026lattice} estimates a pairwise dependence kernel from model weights to rank schedules before decoding. Unlike these two, our cost is fitted once, offline, to counterfactual measurements, and at decoding time it needs only the entropies of the current pass. Its distance term is the idea behind DUS spacing, which is why we compare against DUS directly. We add entropy-dependent spacing inside a greedy construction, repetition deferral and an increasing commit schedule for sampled text, a revision stage, and a blind-judge evaluation of open-ended sampled text. \citet{baule2026rsa} models parallel decoding as random sequential adsorption and finds that dependence errors concentrate in early passes; \citet{olausson2026temperatures} separate the temperature of token sampling from that of position choice.

\paragraph{Remasking and revision.} Predictor-corrector samplers for discrete diffusion \citep{campbell2022ctdd,zhao2024informed} and Token-Critic \citep{lezama2022tokencritic} revise tokens with corrector steps or a learned critic. ReMDM \citep{wang2025remdm} remasks committed tokens during sampling according to a schedule. CaRE \citep{shah2026care} compares remasking strategies at matched compute and finds that on two base models none beats not remasking on MAUVE. \citet{frkovic2026reevaluating} find that confidence remasking adds little under greedy decoding with short blocks. LOOT \citep{zalouk2026loot} trains leave-one-out predictors for self-correction. Spaced revision approximates single-site Gibbs sampling \citep{geman1984gibbs} by redrawing weakly dependent positions in parallel, as chromatic Gibbs samplers do with conditionally independent sites; here the independence is only approximate.

\paragraph{Evaluating open-ended text.} MAUVE \citep{pillutla2021mauve} compares embedding distributions of generated and human text, and Self-BLEU \citep{zhu2018texygen} measures diversity across samples. LLM judges agree well with human preferences in chat evaluation \citep{zheng2023judge}, but have known position, verbosity and self-preference biases, the last linked to a preference for low-perplexity text \citep{wataoka2024selfpref}; we control position by randomization and length by trimming both texts to the same length, and discuss perplexity in \cref{sec:judge}.

\section{Limitations and failure cases}
\label{sec:limitations}

\paragraph{Greedy reasoning.} On GSM8K with LLaDA-8B-Instruct (zero-shot, greedy, 500 development problems), confidence decoders are far better: EB-Sampler reaches 84.4\% with 49 passes and the Fast-dLLM threshold 0.7 reaches 80.4\% with 43, while \dadr{}-96 reaches 64.4\% and \dadr{}-48 62.6\% (\cref{app:gsm8k}). Our order has no left-to-right tendency (Spearman correlation between pass and position 0.06), and in a 24-pass draft the tokens it most often commits in the first pass are end-of-text (510 times over 500 problems) and line breaks, whereas a chain of reasoning is built from left to right. Under greedy decoding, revision changes only 0.3--0.5\% of redraws, because re-predicting a token in context almost always returns the same token, consistent with \citet{frkovic2026reevaluating}. \dadr{} is a decoder for sampled open-ended text.

\paragraph{Evaluation.} All preference results come from one judge model (Claude Opus 5.5), which sees about the first half of each continuation. We have not yet measured its agreement with human readers or with a judge from another model family. Its position bias is small (48.5\% first-position choices), but other biases may remain, including the perplexity effect discussed in \cref{sec:judge}.

\paragraph{Scope.} We evaluate continuation of English web text with 256-token prompts and 768-token outputs at one temperature, without semi-autoregressive blocks; other lengths, temperatures, instruction-following and other languages are untested. Blocks change the picture for confidence-based decoders: in long-form writing with LLaDA-8B-Instruct and blocks of 32, confidence and threshold rules loop in 14--21\% of outputs instead of 92--96\%, and we have not compared them with \dadr{} in that setting. We have not judged \dadr{}-48 against 96-pass baselines on LLaDA. \dadr{} does not close the gap to a same-size autoregressive model, and its outputs still contain invented facts (\cref{app:cases}).

\paragraph{Other.} The cost model was fitted on DiffuMamba and reused unchanged on LLaDA; a model fitted on LLaDA could do better. \dadr{} is less diverse across samples than most baselines and failed the pre-specified diversity clause. Prompts come from DCLM shards that our DiffuMamba never saw, but LLaDA's pretraining data has not been released and may overlap with them.

\section{Conclusion}

For sampled open-ended text, the choice of positions committed in each pass strongly affects the quality of a masked diffusion model's output. A measured three-feature model of within-pass dependence, used in a greedy draft and followed by spaced revision, gives a decoder that a blind judge prefers to seven baselines built on published decoders on LLaDA-8B, at the same number of passes and, on that model, the same wall-clock time. The same experiments show that standard automatic metrics do not rank decoders in this regime, and that diffusion decoding still trails autoregressive decoding of a comparable model. Code, prompts, judge packets, verdicts and the pre-registration log are available at \url{https://github.com/YixiaJack/dadr}.

\bibliographystyle{plainnat}
\bibliography{refs}

\clearpage
\appendix

\section{Judge instructions and protocol}
\label{app:judge}

Each judge instance received the following instructions, with file paths in place of \texttt{<packet>} and \texttt{<verdicts>} and the packet's item count in place of \texttt{N}:

\begin{quote}\small
You are a blind judge of English text quality. Read the JSON file \texttt{<packet>}. It is a list of \texttt{N} items; each has ``id'', ``beginning'' (the start of a web document), and two candidate continuations ``continuation\_1'' and ``continuation\_2'' (both cut to the same length; they may end mid-sentence, which is not a fault).

For each item decide: which continuation reads more like natural, coherent text written by a person, and fits the beginning better? Consider fluency and grammar, garbled or invented words, staying on the topic of the beginning, internal consistency (no self-contradiction, no absurd facts), and repetition. Ignore which one is shorter or where it is cut. You must pick one even if both are poor. Judge each item on its own; do not look for any pattern across items, and do not try to guess how the texts were produced.

Write your verdicts with the Write tool to \texttt{<verdicts>} as a JSON list with one object per item, in the same order as the packet: \{``id'': ``<item id>'', ``better'': 1 or 2, ``confidence'': 1 (near tie), 2 (clear) or 3 (very clear), ``reason'': ``<one short sentence, at most 15 words>''\}. Every one of the \texttt{N} ids must appear exactly once. Do not read or open any other file in that directory or elsewhere (in particular not key.json or other packets/verdicts). When done, reply only with ``done, N verdicts'' where N is the count you wrote.
\end{quote}

A script draws the prompts of each round with a new seed, trims both continuations to the same length, randomizes the order and the item identifiers, and writes the answer key to a separate file. A scoring script joins verdicts with the key and reports win rates, bootstrap intervals over items (2,000 resamples) and sign tests; pooled results use Wilson intervals. Per-round first-position rates ranged from 0.44 to 0.60. In the first main round (seed 0, against ReMDM-loop and the DUS post-filter), \dadr{} had finished 374 of the 500 prompts, and the 40 prompts were drawn from those 374.

\section{Pilot rounds}
\label{app:pilot}

Before the main comparison we ran two pilot rounds on 50 of the development prompts, with 50 pairs per comparison, with \dad{} at temperature 0.95 and the baselines at 0.9. On DUS drafts, spaced revision with untruncated redraws (temperature 1, no top-$p$) had higher MAUVE than revision with truncated redraws (0.824 vs.\ 0.769) and moved entropy and Self-BLEU towards human values, yet the judge preferred the truncated version in 96\% of pairs: the untruncated redraws drew garbled words from the tail of the distribution. Revision also improved a DUS draft (80\% [68, 90] vs.\ the DUS draft alone), so it is not specific to \dad{}. \dad{}-96 was preferred to the DUS post-filter in 74\% [62, 86] of pairs, although its temperature was higher. Because MAUVE and the judge pointed in opposite directions, we made the judge the primary measure for all later comparisons, which were run at a common temperature of 0.9. A third development round, still at temperature 0.95 and with 40 pairs per comparison, tested three changes aimed at off-topic text, all at 96 passes: replacing two of the four revision sweeps with rewriting the four lowest-scored 16-token spans (preferred to the unchanged \dadr{} in 15--20\% of pairs), guiding the revision sweeps by the prompt (42\%), and drafting in three left-to-right stages (38\%, against \dad{}-96). None was adopted. The packets and verdicts of all rounds are released with the code.

\section{Pairwise costs and joint effects}
\label{app:pairwise}

A cost built from pairs could miss a position that is pushed jointly by two commits. On DiffuMamba, we took 384 states visited by \dad{}-48 and \dad{}-24 drafts, committed the positions of each pass one at a time in random order, and compared the KL at each position with the sum of the KLs caused by each earlier position alone. With two or more earlier positions the joint effect was 0.89--0.96 times the pairwise sum, with every 95\% interval inside $[0.8, 1.25]$ and excluding 1: slightly sub-additive, and not growing with the number of earlier positions. The summed pairwise cost ordered \dad{}'s set and a random set of the same size the same way as the measurement in 97--98\% of states. Outside the last pass, \dad{}'s sets carried 7--11\% of the measured dependence of random sets of the same size. The last pass, which must commit every remaining position, is different: there \dad{}'s set is as dependent as a random one, and it carries 41--58\% of a draft's summed dependence. This concentration is one motivation for following the draft with revision.

\section{Indirect fit of the cost model on LLaDA-8B}
\label{app:llada-fit}

The block-masking measurements of \cref{sec:why-revision} give, for each masked position $i$, the KL between its leave-one-out and block-masked conditionals. We modeled this KL as $\sum_j \Dhat(j \to i)$ over the other masked positions $j$, with $\Dhat$ of the form of \cref{eq:model}, and fitted it by least squares on the log scale. The fit explains 79\% (DUS drafts) and 77\% (human text) of the variance of the log KL. The distance weights fall steeply from distance 1 to distance 9--16 and are roughly flat beyond, and the exponent of the affected position's entropy is about 0.96, compared with 0.55 on DiffuMamba. The shape matches the DiffuMamba fit; the coefficients differ, and we did not test whether LLaDA-specific coefficients improve \dad{}.

\section{Wall-clock time}
\label{app:speed}

\begin{table}[H]
\centering
\caption{Decoding throughput, one job per model on one GPU, 100 prompts, batches of 16; model loading and the first warm-up pass excluded. Rel.\ time is decoding time relative to Random~8; a repeated Random~8 run at the end of each job differed by $-0.05\%$ (LLaDA) and $+0.25\%$ (DiffuMamba). The dependence budget was not timed.}
\label{tab:speed}
\small
\begin{tabular}{@{}lccccc@{}}
\toprule
& & \multicolumn{2}{c}{LLaDA-8B-Base (H200)} & \multicolumn{2}{c}{DiffuMamba-290M (L40S)} \\
\cmidrule(lr){3-4}\cmidrule(l){5-6}
Decoder & Passes & tokens/s & rel.\ time & tokens/s & rel.\ time \\
\midrule
Random 8 & 96 & 95.8 & 1.000 & 660.1 & 1.000 \\
DUS post-filter & 96 & 94.9 & 1.010 & --- & --- \\
Bisection order & 96 & 95.9 & 0.999 & --- & --- \\
KLASS (random floor) & 96 & 94.3 & 1.016 & --- & --- \\
ReMDM-loop & 96 & 96.3 & 0.995 & --- & --- \\
ReMDM-confidence & 96 & 96.3 & 0.995 & --- & --- \\
CaRE-entropy & 96 & 96.4 & 0.994 & --- & --- \\
\dad{}-96 & 96 & 93.8 & 1.022 & 532.8 & 1.239 \\
\dadr{}-96 & 96 & 95.2 & 1.007 & 619.6 & 1.065 \\
\dadr{}-48 & 48 & 189.5 & 0.506 & 1{,}207.3 & 0.547 \\
\bottomrule
\end{tabular}
\end{table}

\section{DiffuMamba-290M}
\label{app:mamba}

We developed \dadr{} on DiffuMamba and confirmed each component on a fresh set of 3,000 prompts drawn from held-out DCLM shards only after the decision rule for that component had been written; no prompt was reused across sets. The rules required the paired Gen PPL ratio to have a 95\% bootstrap interval below 1, MAUVE not to drop by more than its spread over k-means runs, and rep-4 and Self-BLEU-4 not to rise by more than 0.01. The judge was not used on this model. \dad{} and \dadr{} sample at temperature 0.95 here, which brings their Self-BLEU-4 to the level of the baselines at 0.9. \Cref{tab:mamba} shows the last two sets.

\begin{table}[H]
\centering
\caption{DiffuMamba-290M on two held-out sets of 3,000 prompts (A and B). Paired Gen PPL ratios with bootstrap 95\% intervals: on set A, \dadr{}-96 : Random~8 0.653 [0.644, 0.662], : DUS post-filter 0.710 [0.700, 0.720], : \dad{}-96 0.823 [0.811, 0.835]; on set B, \dadr{}-96 : Random~8 0.653 [0.644, 0.662] and \dadr{}-48 : Random~8 0.782 [0.772, 0.792]. The two \dadr{}-96 : Random~8 ratios agree by coincidence; the other paired statistics differ (per-prompt Gen PPL win rate 0.896 vs.\ 0.891, MAUVE gap $+0.088$ vs.\ $+0.111$).}
\label{tab:mamba}
\small
\begin{tabular}{@{}llccccc@{}}
\toprule
Set & Decoder & Passes & Gen PPL & MAUVE $\uparrow$ & rep-4 $\downarrow$ & Self-BLEU-4 $\downarrow$ \\
\midrule
\multirow{5}{*}{A} & Random 8 & 96 & 44.3 & 0.751 & 0.029 & 0.419 \\
 & DUS post-filter & 96 & 40.7 & 0.793 & 0.032 & 0.422 \\
 & \dad{}-96 & 96 & 35.1 & 0.834 & 0.028 & 0.416 \\
 & \dadr{}-96 & 96 & 28.9 & 0.840 & 0.020 & 0.422 \\
 & \emph{Human} & --- & 21.9 & --- & 0.038 & 0.290 \\
\midrule
\multirow{4}{*}{B} & Random 8 & 96 & 44.3 & 0.756 & 0.029 & 0.417 \\
 & \dadr{}-48 & 48 & 34.6 & 0.862 & 0.017 & 0.416 \\
 & \dadr{}-96 & 96 & 28.9 & 0.868 & 0.020 & 0.427 \\
 & \emph{Human} & --- & 22.3 & --- & 0.037 & 0.287 \\
\bottomrule
\end{tabular}
\end{table}

\section{Entropy matching}
\label{app:calibration}

\begin{figure}[H]
  \centering
  \includegraphics[width=\linewidth]{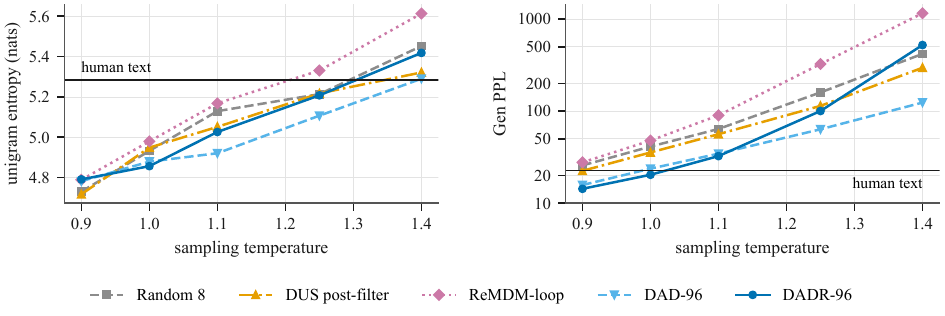}
  \caption{Unigram entropy (left) and Gen PPL (right) against sampling temperature on 128 calibration prompts (LLaDA-8B-Base, 96 passes). Reaching human entropy (5.28 nats) takes temperatures of 1.21--1.39, where Gen PPL is 121--223 (log-linear interpolation between grid temperatures), 5--10 times the human value of 22.7.}
  \label{fig:calibration}
\end{figure}

\section{Additional results}
\label{app:extra}

\begin{table}[H]
\centering
\caption{Pairs (of 40) in which the judge preferred the first decoder, per seed. Every per-seed bootstrap interval lies above 50\% except for \dadr{} vs.\ \dad{}-96, whose pooled interval is above 50\%.}
\label{tab:perseed}
\small
\begin{tabular}{@{}lccc@{}}
\toprule
Comparison & Seed 0 & Seed 1 & Seed 2 \\
\midrule
\dadr{} vs.\ ReMDM-loop & 36 & 36 & 39 \\
\dadr{} vs.\ bisection order & 37 & 35 & 33 \\
\dadr{} vs.\ DUS post-filter & 35 & 34 & 34 \\
\dadr{} vs.\ Random 8 & 36 & 35 & 32 \\
\dadr{} vs.\ KLASS (random floor) & 35 & 32 & 35 \\
\dadr{} vs.\ ReMDM-confidence & 33 & 35 & 33 \\
\dadr{} vs.\ CaRE-entropy & 31 & 35 & 34 \\
\dadr{} vs.\ dependence budget & 33 & 30 & 34 \\
\dad{}-96 vs.\ dependence budget & 28 & 31 & 28 \\
\dadr{} vs.\ \dad{}-96 & 26 & 25 & 26 \\
\bottomrule
\end{tabular}
\end{table}

\begin{figure}[H]
  \centering
  \includegraphics[width=\linewidth]{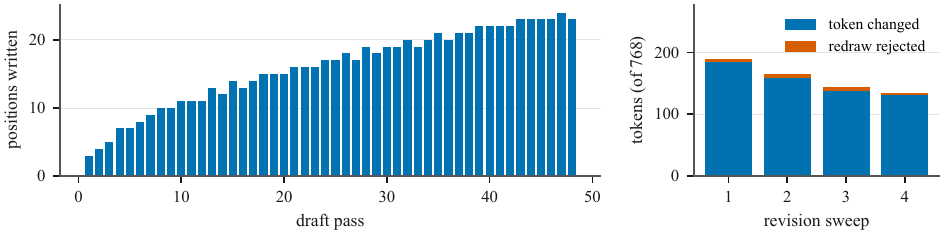}
  \caption{The \dadr{} trace of \cref{fig:trace}. Left: positions written in each of the 48 draft passes (schedule exponent $\rho = 1.5$). Right: tokens changed and redraws rejected by the repetition guard in each revision sweep.}
  \label{fig:trace-counts}
\end{figure}

\paragraph{Revision statistics.} On 100 prompts, \dadr{}-96 made 307,200 redraws, of which 66,772 (21.7\%) proposed a different token; the repetition guard rejected 4,535 of these (6.8\%).

\section{Where each decoder writes}
\label{app:order}

We classified every run of positions committed together in one pass by whether its left and right neighbors were already written: extending text to the right, extending it to the left, filling a gap, or starting in empty space. On LLaDA-8B-Base continuation, random order (16 positions per pass) and the DUS post-filter start 33--34\% of their tokens in empty space and split the rest evenly. \dad{}-96 starts only 20\% in empty space and extends written text to the right in 36\% of cases and to the left in 23\%. Like random order and DUS, it commits almost all tokens singly (mean run length 1.0). Whitespace and line breaks make up 8\% (random order), 10\% (DUS post-filter) and 10\% (\dad{}-96) of the tokens written in early passes, but 49\% for the collapsed top-8 confidence decoder, whose runs are longer (mean 1.7).

\section{GSM8K}
\label{app:gsm8k}

\begin{table}[H]
\centering
\caption{GSM8K with LLaDA-8B-Instruct: zero-shot, 256 generated tokens, greedy, 500 development problems from the training split (absolute accuracy may be inflated by instruction tuning). Confidence decoders use blocks of 32; \dad{} and \dadr{} run without blocks. On the 1,319 test problems, the default decoder reaches 77.9\% $\pm$ 1.1, in line with published numbers.}
\label{tab:gsm8k}
\small
\begin{tabular}{@{}lcc@{}}
\toprule
Decoder & Passes & Accuracy (\%) \\
\midrule
Default (1 position per pass) & 256 & 82.4 \\
Top-4 confidence & 64 & 78.6 \\
Top-8 confidence & 32 & 59.0 \\
Fast-dLLM threshold 0.7 / 0.9 & 43 / 71 & 80.4 / 83.2 \\
EB-Sampler, entropy bound 2 / 1 & 49 / 67 & 84.4 / 84.8 \\
\dad{}-48 draft & 48 & 62.2 \\
\dadr{}-48 & 48 & 62.6 \\
\dadr{}-96 & 96 & 64.4 \\
\bottomrule
\end{tabular}
\end{table}

\section{Examples}
\label{app:cases}

The examples come from the main comparison at temperature 0.9. Quotations are excerpts; the judge's reason is given in parentheses.

\paragraph{Staying on topic.} The prompt ends: ``\ldots an exhibition on the innovation and exciting modern architecture of the region and how they embrace the human and societal perspective''.
\begin{itemize}
  \item \dadr{}: ``in their designs, how from the Finnish in their forests, Icelandic in their mountains and Swedish in their spacious suburbs, the modern styles have still managed to find a common house for humanity\ldots''
  \item ReMDM-loop: ``\ldots But I did have some time to end the day at the Louisiana Cathedral\ldots'' (invents a cathedral and becomes garbled)
  \item DUS post-filter: ``\ldots This entire article is out of date. The big dog photo was taken from May 2020\ldots'' (drifts into dingoes, Florida and a fake URL)
\end{itemize}

\paragraph{Consistency.} The prompt, about pregnancy and heart disease, ends: ``Such a person will not face an appreciably increased risk, and''.
\begin{itemize}
  \item \dadr{}: ``her chances of a good outcome are as good as those of any other pregnant woman\ldots''
  \item ReMDM-loop: ``\ldots newborn oral acidatase screening will likely be necessary\ldots'' (invents medical terms)
  \item DUS post-filter: ``\ldots cesarean delivery may be recommended. Such a woman can have a pregnancy as early as possible\ldots'' (contradicts itself)
\end{itemize}

\paragraph{What revision does.} In a passage on Darwin and sexual selection, revision turned ``have been an evolutionary gift from the female for her mate'' (logic reversed) into ``have won the excellent taste of the females of their kind'', which fits the prompt. In the same passage it replaced ``male peacock'' by ``fine peacock'' (neutral) and ``a present offered by the male'' by ``a protection afforded by the male'' (worse). Some accepted words had probability below 1\%.

\paragraph{A loss.} For a chemistry paper, \dadr{} wrote acknowledgments listing a Japanese grant, an NIH alcohol-abuse grant and a US Army grant for a study of prehistoric California, and the judge preferred the DUS post-filter.

\section{Hyperparameters}
\label{app:hparams}

\begin{table}[H]
\centering
\caption{Settings of the main LLaDA-8B experiments.}
\label{tab:hparams}
\small
\begin{tabular}{@{}p{0.3\linewidth}p{0.65\linewidth}@{}}
\toprule
Setting & Value \\
\midrule
Prompt / continuation length & 256 GPT-2 tokens (re-encoded) / 768 tokens \\
Token sampling & temperature 0.9, top-$p$ 0.9, top-$k$ 4096 for all decoders and both stages; \dadr{}-48 redraws at temperature 0.98 \\
Cost model & \cref{eq:model,eq:cost}, coefficients fitted on DiffuMamba-290M; distance bins 1, 2, 3--4, 5--8, 9--16, 17--32, 33--64, 65+; entropies of the temperature-scaled distributions, $\epsilon = 10^{-4}$ \\
\dad{} schedule & committed fraction $(t/K)^{1.5}$ after pass $t$; first position of each pass uniform at random \\
Repetition deferral and guard & 4-grams within the continuation \\
\dadr{}-96 & 48 draft passes; 4 sweeps with spacing 12 (64 positions per pass) \\
\dadr{}-48 & 24 draft passes; 3 sweeps with spacing 8 (96 positions per pass) \\
Judge & Claude Opus 5.5; 40 pairs per comparison and seed; packets of 20--25 pairs \\
\bottomrule
\end{tabular}
\end{table}

\end{document}